\documentclass[10pt,twocolumn,letterpaper]{article}
\usepackage[pagenumbers]{cvpr}
\usepackage[utf8]{inputenc}
\usepackage[T1]{fontenc}
\usepackage{multirow}
\usepackage{tabularx}
\usepackage{booktabs}
\usepackage{amsfonts}
\usepackage{nicefrac}
\usepackage{microtype}
\usepackage[table]{xcolor}
\usepackage{graphicx}
\usepackage{amsmath}
\usepackage{wrapfig}
\usepackage{makecell}
\usepackage{caption}
\usepackage{float}
\usepackage{colortbl}
\usepackage{dblfloatfix}
\usepackage{placeins}
\usepackage{tcolorbox}
\tcbuselibrary{breakable}
\usepackage{needspace}
\definecolor{cvprblue}{rgb}{0.21,0.49,0.74}
\usepackage[breaklinks,colorlinks,allcolors=cvprblue]{hyperref}

\definecolor{lightblue}{RGB}{173,216,230}
\definecolor{lightgreen}{RGB}{144,238,144}
\definecolor{lightyellow}{RGB}{255,255,153}
\tcbset{boxrule=0.5pt,arc=1pt,left=5pt,right=5pt,top=4pt,bottom=4pt,
  fonttitle=\small\bfseries}
\newcommand{\modelname}{ChartAlign}
\newcommand{\dataname}{ChartPairs}
\def\etal{{\emph{et al}.}}

\def\ie{{\emph{i.e.}}}

\title{ChartAlign: Decoder-Free Visual Adaptation for Pictorial Chart Understanding in Large MLLMs}
\hypersetup{
  pdftitle={ChartAlign: Decoder-Free Visual Adaptation for Pictorial Chart Understanding in Large MLLMs},
  pdfauthor={Jing Xu, Lutao Yan, Zhihao Shuai, Yiyun Chen, Weikai Yang}
}
\author{Jing~Xu \quad Lutao~Yan \quad Zhihao~Shuai \quad Yiyun~Chen \quad Weikai~Yang\thanks{Corresponding author.}\\
The Hong Kong University of Science and Technology (Guangzhou), Guangzhou, China}

\begin{document}
\maketitle
\begin{abstract}
Despite significant advances in Multimodal Large Language Models (MLLMs) for standard chart understanding, existing models experience substantial performance degradation when presented with semantically equivalent variants of the standard chart, such as standard charts without numerical data labels
or pictorial charts with complex visual elements.
This suggests that existing MLLMs rely heavily on textual cues and standard shapes, motivating adaptation of their visual representations.
To address this issue, we first introduce \textbf{ChartPairs}, a novel dataset consisting of pairs of standard charts and their visually diverse yet semantically equivalent variants.
Leveraging this dataset, we propose \textbf{ChartAlign}, a lightweight instance-level alignment method that adapts the vision tower and projector without loading or fine-tuning the LLM backbone.
Unlike QA-supervised fine-tuning, ChartAlign requires only paired images.
It aligns spatial features between equivalent standard and pictorial charts, using the frozen original model as a reference for feature retention.
Across eight MLLMs, ChartAlign improves pictorial chart QA accuracy by 9.3--22.7 percentage points while largely preserving standard-chart performance.
The gains also extend to real-world pictorial charts and chart-to-table extraction.
On Qwen3.5-9B, ChartAlign outperforms QA-supervised fine-tuning on unlabeled WildPictorials while reducing GPU-hours by a factor of 11.9.
% Even MLLMs with hundreds of billions of parameters can be adapted on a single 24GB RTX 4090.
% Adapting DeepSeek-V4.1-Flash takes 7.3 hours on a single 24GB RTX 4090.
% With quantized inference, unlabeled pictorial QA accuracy on ChartPairs improves from 58.09\% to 82.59\% at 10\% numerical tolerance.
\end{abstract}

\section{Introduction}
\label{sec:introduction}

Charts play a vital role in visualizing complex data and facilitating effective communication in various domains, including scientific research~\cite{hsu-etal-2021-scicap-generating}, decision-making, and emotional communication~\cite{lan-etal-2024-affective}.
Recently, Multimodal Large Language Models (MLLMs) have demonstrated remarkable capabilities in understanding and interpreting standard charts, bridging the gap between visual data representations and natural language understanding~\cite{chartmllm, zhang-etal-2024-tinychart, xu2025chartmoe, masry-etal-2024-chartinstruct, chen-etal-2024-onechart}.

Despite these advancements, existing models often struggle with visually diverse yet semantically equivalent charts.
For example, Wu~\etal~\cite{wu-etal-2024-chartinsights} report a 23.8\% average performance drop when textual annotations are removed.
Even Qwen3.5-397B-A17B~\cite{qwen2026qwen35} drops from 91.03\% on standard charts to 80.27\% on pictorial charts, averaging conditions with and without numerical data labels.
These findings suggest that reliance on textual annotations and standard visual patterns limits MLLMs' robustness to diverse chart renderings, motivating adaptation of their visual representations.

To address these challenges, it is necessary to adapt models to more diverse charts.
Answer-supervised adaptation can require substantial additional QA data to cover diverse tasks and question formulations, yet transfer beyond this coverage is not guaranteed.
Aligning paired chart images instead provides supervision without specifying downstream questions or answers.
Answer-supervised adaptation also requires language-backbone computation even when only the visual parameters are updated.
For hundred-billion-parameter VLMs, BF16 model weights alone exceed the memory of a single 24GB RTX 4090.
This motivates adapting the visual pathway without loading the language backbone during training.

To support this, we first introduce \textbf{\dataname{}}, a carefully constructed dataset containing pairs of standard charts and their semantically equivalent counterparts with diverse visual styles.
Leveraging this dataset, we propose \textbf{\modelname{}}, a novel instance-level alignment method for the visual pathway of MLLMs, comprising the image encoder and projector.
Compared to traditional distribution-level alignment methods, our instance-level method directly aligns feature representations of paired charts.
This encourages visual consistency and semantic preservation across diverse chart renderings while avoiding costly full-model retraining.
The student vision tower and projector start from the official checkpoint and learn from a frozen copy of its visual pathway, with same-image feature retention to constrain drift.
Furthermore, the adapted encoder and projector can be inserted into existing MLLMs at inference time, offering a practical plug-and-play deployment path compatible with diverse chart-related tasks.
The evaluation results demonstrate the effectiveness of our method in improving pictorial chart QA across the Qwen3.5 family, DeepSeek-V4.1-Flash~\cite{deepseekai2026deepseekv41flash}, and InternVL3.5-8B~\cite{wang2025internvl3_5}.
On a single 24GB RTX 4090, the Qwen3.5-397B-A17B and DeepSeek visual pathways train in 5.05 and 7.30 hours with peak allocated memory of 9.62 and 10.54 GiB, respectively.
Their pictorial QA gains are 9.45 and 12.67 percentage points at 10\% tolerance.

The primary contributions of our work are:
\begin{itemize}\setlength\itemsep{0em}
\item We characterize the sensitivity of existing MLLMs to numerical-label removal and pictorial rendering changes.
\item We construct and release \textbf{\dataname{}}, a paired chart dataset that enables effective instance-level alignment across diverse visual styles (4{,}616 underlying chart specifications covering bar, pie, line, and scatter, each rendered into paired variants).
\item We propose \textbf{\modelname{}}, an instance-level alignment strategy for the visual pathway that improves chart robustness while preserving the existing language interface.
\item We demonstrate single-RTX-4090 visual adaptation for large MLLMs, with QA comparisons across Qwen3.5 (up to 397B), DeepSeek-V4.1-Flash, and InternVL3.5-8B, evaluating pictorial gains and retention on standard charts.
\end{itemize}

\section{Related Work}

\subsection{Chart Understanding Models}
General-purpose MLLMs connect visual representations to language models through learned interfaces.
BLIP-2 uses a querying transformer to bridge frozen image and language models~\cite{li2023blip2}, while LLaVA learns the connection through visual instruction tuning~\cite{liu2023visualinstructiontuning,liu2024improved}.
For chart understanding, structured prediction provides supervision beyond natural-language answers.
Pix2Struct uses screenshot parsing for pretraining~\cite{lee2023pix2struct}, and MatCha combines chart derendering with mathematical reasoning~\cite{liu-etal-2023-matcha}.
DePlot converts charts into tables for subsequent language-model reasoning~\cite{liu-etal-2023-deplot}.

Instruction tuning extends these capabilities to diverse chart tasks.
ChartLlama, ChartInstruct, ChartMLLM, and MMC use chart-focused instruction data~\cite{han2023chartllama,masry-etal-2024-chartinstruct,chartmllm,liu-etal-2024-mmc}.
ChartAssistant combines chart-to-table pretraining with multitask instruction tuning~\cite{meng-etal-2024-chartassistant}, while ChartPaLI transfers reasoning through LLM-generated rationales~\cite{carbune-etal-2024-chart}.
Architectural approaches include ChartMoE's expert connectors~\cite{xu2025chartmoe} and TinyChart's visual token merging alongside program-of-thoughts learning~\cite{zhang-etal-2024-tinychart}.
Our focus is adapting an existing model to pictorial renderings using paired images, without requiring additional question--answer supervision.

\subsection{Robustness to Chart Appearance}
Chart understanding also requires recovering data when familiar visual cues change.
ChartInsights examines sensitivity to chart modifications, including the removal of textual annotations~\cite{wu-etal-2024-chartinsights}.
ChartBench evaluates complex chart reasoning, including value reading without numerical data labels~\cite{xu2023chartbench}.
InfoChartQA pairs infographic and plain charts to evaluate both data-fact and visual-element questions, including visual metaphors~\cite{xie2025infochartqa}.
Our work also uses paired renderings, with a focus on training visual adaptation and controlling numerical-label conditions.
ChartPairs combines generative and rule-based construction to supply standard--pictorial pairs both with and without numerical data labels.
These pairs support learning to read quantities encoded by pictorial marks without prescribing downstream questions.

\subsection{Visual Feature Adaptation}
Feature alignment transfers representations across domains or models.
Deep Domain Confusion and Deep Adaptation Networks use maximum mean discrepancy to match feature distributions across domains~\cite{tzeng2014deepdomainconfusionmaximizing,long2015learning}.
FitNets uses intermediate teacher features to supervise a compact student~\cite{romero2015fitnets}.
ChartAlign shares the principle of feature supervision, but adapts a model across renderings rather than compressing it.
Each pictorial image has a standard counterpart with the same data and numerical-label condition, providing an approximate spatial target beyond distribution matching.
The frozen official vision tower and projector supply paired targets and same-image supervision to constrain drift.
Their trainable copies adapt without loading the language decoder, keeping its weights and interface dimensions fixed.

\begin{figure*}[t]
    \centering
    \includegraphics[width=\linewidth]{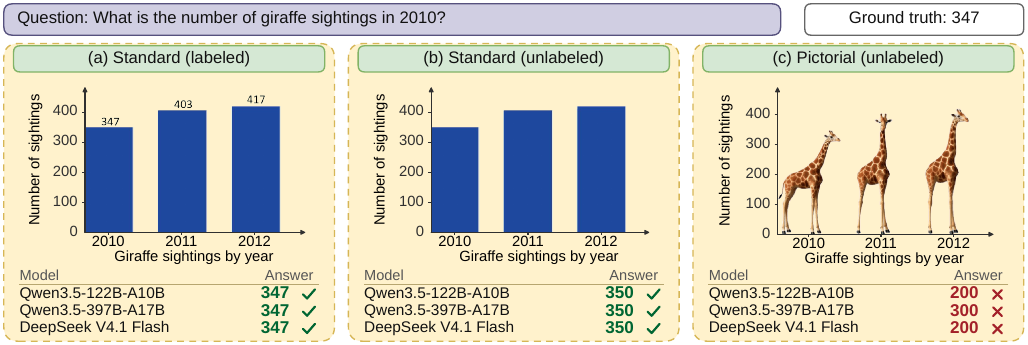}
    \caption{Responses of large MLLMs to the same question across three chart variants. The models read the standard charts accurately, with or without numerical labels, but underestimate the value in the unlabeled pictorial chart.}
    \label{fig:preliminary}
\end{figure*}

\section{Chart Reading under Rendering Changes}
\label{sec:preliminary}
Figure~\ref{fig:preliminary} illustrates a remaining difficulty for large MLLMs: all three queried models read the standard chart accurately, including without numerical labels, but underestimate the value in its pictorial variant.
ChartPairs varies both the visual style (standard or pictorial) and the presence of numerical data labels.
Without numerical labels, titles, axes, and category names may still remain.
For the official Qwen3.5-397B-A17B, standard-chart accuracy is 91.03\%, compared with 80.27\% on pictorial charts after averaging the two label conditions (Table~\ref{tab:main_results}).
InternVL3.5-8B shows the same qualitative pattern.
These observations motivate adapting visual representations for pictorial charts while retaining performance on labeled and standard charts.

\section{Method}
\label{sec:method}

\subsection{Overview}

\begin{figure*}[t]
    \centering
    \includegraphics[width=\linewidth]{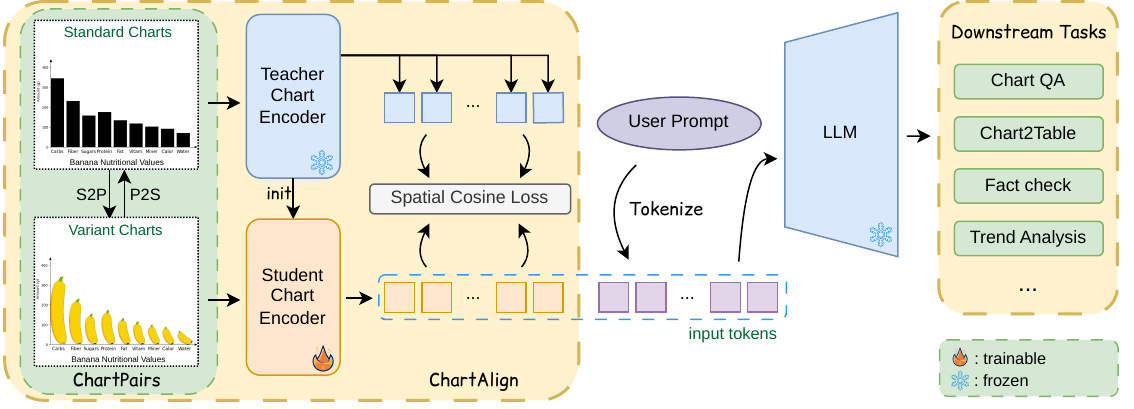}
    \caption{Overview of \modelname{}. Left: The student aligns pictorial features with frozen teacher features from paired standard charts using spatial cosine loss. Projectors and same-image retention terms are omitted for clarity. Right: The adapted encoder and projector connect to the unchanged LLM for inference.}
    \label{fig:method}
\end{figure*}

To overcome the limitations of MLLMs in understanding visually diverse charts, we propose a framework combining \textbf{\dataname{}}, a dataset of semantically equivalent chart pairs, and \textbf{\modelname{}}, a paired spatial-alignment method for visual pathways.
We use \emph{encoder} to refer to the vision tower alone and \emph{visual pathway} to refer to the encoder together with its projector or merger.
As depicted in Figure~\ref{fig:method}, \modelname{} uses the official visual pathway of a post-trained MLLM as a frozen teacher ($f_t$) and initializes a student pathway ($f_s$) from the same checkpoint.
The student visual pathway is then optimized to align feature representations of paired charts within \dataname{}.
The standard rendering provides a reference for how the official model represents the same underlying data without pictorial styling.
Paired images therefore supply an adaptation target in the model's existing visual feature space without requiring a new question--answer mapping.
Training uses only images and visual features, without constructing the language decoder or using QA supervision.

\subsection{\dataname{}}

\subsubsection{Chart Variants}
We consider four chart variants: standard charts with labels ($C^{\mathrm{s},1}$), standard charts without labels ($C^{\mathrm{s},0}$), pictorial charts with labels ($C^{\mathrm{p},1}$), and pictorial charts without labels ($C^{\mathrm{p},0}$).

\subsubsection{Chart Generation}
\label{sec:generation}
The key to constructing \dataname{} is to generate semantically equivalent chart pairs with different visual styles.
To achieve this, we employ two parallel pipelines: a Pictorial-to-Standard (P2S) pipeline that first constructs pictorial charts through generative AI and then extracts the equivalent standard charts, and a Standard-to-Pictorial (S2P) pipeline that first renders standard charts and then transforms them into pictorial ones.
This dual-pipeline architecture addresses fundamental limitations inherent to each individual one: the P2S method excels at producing visually coherent and aesthetically pleasing charts but struggles with precise data fidelity, while the S2P method offers explicit control of the rendered data but may lack aesthetics and creativity.
By developing both pipelines in parallel, \dataname{} contains more diverse charts and also provides users with flexibility to prioritize either of them if they have specific needs in their applications.

\noindent\textbf{Pictorial-to-Standard (P2S) Pipeline}.
The P2S pipeline comprises three stages: (1) diffusion-based pictorial chart generation, (2) salient visual component segmentation, and (3) generation of chart variants.
Specifically, it first utilizes Flux~\cite{flux2024} to generate initial pictorial chart prototypes from textual prompts.
This method, despite its visual coherence and aesthetics, usually exhibits two critical artifacts: inconsistent textual annotations and visual element overlap.
To resolve these issues, we use a text-guided detection and segmentation pipeline to extract visual components and remove textual labels and axes, where Grounding DINO~\cite{liu2023grounding} performs semantic component detection and SAM-2~\cite{ravi2024sam2} executes pixel-precise segmentation.
We discard generated bar charts when the bottom edges of their object bounding boxes are not aligned within a predefined tolerance.
Based on the segmentation results, we calculate the bounding box of each element and derive the corresponding data values, which allows us to generate the four chart variants by adding the correct axes and optional numerical data labels to processed pictorial charts and standard charts.\looseness=-1

\noindent\textbf{Standard-to-Pictorial (S2P) Pipeline}.
Despite the P2S pipeline's ability to generate visually appealing charts, it sometimes fails to accurately represent data values due to segmentation errors, which may lead to potential misinterpretations.
To overcome this, we developed an S2P pipeline that controls the rendered data values by first rendering standard charts and then converting them into pictorial ones.
Since standard charts with and without numerical data labels are straightforward to generate, we focus on pictorialization in two~stages:

\noindent\underline{Retrieve Relevant Visual Elements}.
The first step is to determine the semantics of the chart and select relevant visual elements.
To achieve this, we first construct a library of over 500 thematic icons, covering diverse categories such as animals, plants, and objects.
Then, for each chart, we analyze the title and data categories to determine the semantics of the chart and select the most relevant visual elements.
We retrieve relevant icons by cosine similarity between CLIP~\cite{Radford2021} text embeddings of the chart title and category names and CLIP image embeddings of candidate icons.

\noindent\underline{Synthesize Pictorial Charts}.
The second step is to synthesize pictorial charts by replacing standard visual elements with thematic icons.
  Following Shi~\etal{}~\cite{shi2023supporting}, we consider four chart types—bar chart, line chart, pie chart, and scatter plot—and adopt widely used transformation methods tailored to each chart type.
For bar chart generation, our pipeline replaces traditional bars with vertically stacked thematic icons, calculating required icon quantities from data values and positioning them to form coherent structures with synchronized Y-axis scales.
Line chart generation preserves trend lines while replacing standard markers with appropriately sized thematic icons at the corresponding data coordinates.
Pie chart generation applies icon tiling within transparent sectors, using path clipping to confine patterns within boundaries.
Scatter plot generation directly substitutes data points with thematic icons, using adaptive sizing based on distribution density to maintain visual clarity and proper aspect ratios.

\subsubsection{Paired Chart Construction}
\label{sec:chart_construction}
For each chart source $i$, we form a standard--pictorial pair separately for each numerical-label condition $\ell\in\{0,1\}$ (0: without labels, 1: with labels):
\begin{equation}
\mathcal D=\{(C_i^{\mathrm{s},\ell},C_i^{\mathrm{p},\ell}):i=1,\ldots,N,\ \ell\in\{0,1\}\}.
\end{equation}
This gives $M=2N$ same-label pairs from $N$ chart sources.
Each pair shares the same data and label condition, while appearance and local layout may differ.

\subsection{\modelname{}}
We apply the same alignment and feature-retention objective to all adapted models.
Let $f_t$ denote the frozen official visual pathway and $f_s$ its trainable copy, including the projector or merger producing features at the language interface.
Reindex the $M$ pairs as $(x_i^s,x_i^p)$, $i=1,\ldots,M$, where each index identifies a chart source and a label condition.
Bilinear resampling $R_i$ on normalized two-dimensional image coordinates places teacher standard features on the pictorial token grid.
This defines an approximate spatial correspondence, with $R_i$ reducing to the identity when the grids match.

\noindent\textbf{Paired alignment.}
For pair $i$ with $K_i$ positions on the pictorial alignment grid, define $z_{ik}=f_s(x_i^p)_k$ and $t_{ik}=R_i(f_t(x_i^s))_k$.
The alignment loss averages token cosine distances within each pair, then averages over all $M$ pairs:
\begin{equation}
\mathcal L_{\mathrm{align}}=\frac1M\sum_{i=1}^{M}\frac1{K_i}
\sum_{k=1}^{K_i}\left[1-\cos(z_{ik},t_{ik})\right].
\end{equation}
Pairing provides a more specific target than matching marginal distributions alone~\cite{tzeng2014deepdomainconfusionmaximizing,long2015learning}.

\noindent\textbf{Same-image retention.}
For feature tensors of equal shape, define relative mean squared error
\begin{equation}
E(A,B)=\frac{\operatorname{mean}[(A-B)^2]}
{\max(\operatorname{mean}[B^2],10^{-6})}.
\end{equation}
We retain official features on both paired images:
\begin{equation}
\begin{aligned}
\mathcal L_{\mathrm{consistent}}=\frac1M\sum_{i=1}^M
\big[&E(f_s(x_i^s),f_t(x_i^s))\\
&+0.1E(f_s(x_i^p),f_t(x_i^p))\big].
\end{aligned}
\label{eql:consistency}
\end{equation}
To preserve standard-chart representations beyond ChartPairs, each pair is accompanied by two ChartQA training images $u_{i1},u_{i2}$ for same-image feature retention.
The complete objective is:
\begin{equation}
\begin{aligned}
\mathcal L={}&\mathcal L_{\mathrm{align}}+\mathcal L_{\mathrm{consistent}}\\
&+\frac{0.25}{M}\sum_{i=1}^{M}\sum_{j=1}^{2}
E(f_s(u_{ij}),f_t(u_{ij})).
\end{aligned}
\end{equation}

\noindent\textbf{Training inputs and installation.}
Model-specific visual inputs and TinyChart's merged-token handling are detailed in Appendix~\ref{sec:supp_training_recipes}.
After training, the adapted encoder and projector replace their official counterparts, leaving language weights and interface dimensions unchanged.

\begin{table*}[!t]
\caption{Chart QA accuracy (\%, numerical tolerance: 10\% on ChartPairs, 5\% on external benchmarks). ChartPairs averages numerical-label conditions. Avg. averages Pictorial and Standard. ``dl'' denotes numerical data labels. Param. lists vision encoder + other parameters (B=$10^9$, M=$10^6$). Indented rows add ChartAlign to the preceding model. Bold marks the higher score within each model pair (ties unbolded).}
\label{tab:main_results}
\centering
\begingroup
\small
\setlength{\tabcolsep}{4pt}
\renewcommand{\arraystretch}{1.02}
\begin{tabularx}{\linewidth}{@{}ll*{7}{>{\centering\arraybackslash}X}@{}}\toprule
\multirow{2}{*}{Model} & \multirow{2}{*}{Param.}
& \multicolumn{3}{c}{ChartPairs}
& \multicolumn{2}{c}{WildPictorials}
& \multicolumn{2}{c}{ChartQA} \\
\cmidrule(lr){3-5}\cmidrule(lr){6-7}\cmidrule(lr){8-9}
& & Pictorial & Standard & Avg. & w/ dl & w/o dl & Aug. & Human \\ \midrule

\multicolumn{9}{l}{\textbf{General-purpose Multi-modal Large Language Models}} \\ \midrule
LLaVA-HR-7B \cite{luo2025feast} & 0.5B+6.8B & 22.87 & 23.72 & 23.30 & 29.20 & 15.04 & 21.20 & 26.96 \\
LLaVA-HR-13B & 1.2B+13.0B & 25.48 & 26.22 & 25.85 & 30.09 & 18.58 & 26.32 & 29.20 \\
LLaVA-1.6-13B \cite{liu2024llavanext} & 0.3B+13.0B & 45.95 & 56.47 & 51.21 & 62.39 & 40.71 & 72.00 & 51.76 \\
\addlinespace[3pt]
Qwen3.5-9B~\cite{qwen2026qwen35} & 0.4B+9.0B & 75.75 & \textbf{88.95} & 82.35 & 72.12 & 49.56 & 94.40 & 75.76 \\
\rowcolor{black!4} \hspace{1em}+ ChartAlign & 0.4B+9.0B & \textbf{87.75} & 88.87 & \textbf{88.31} & \textbf{73.89} & \textbf{57.08} & 94.40 & 75.76 \\
\addlinespace[3pt]
Qwen3.5-122B-A10B~\cite{qwen2026qwen35} & 0.4B+122.1B & 79.10 & \textbf{90.47} & 84.78 & 79.65 & 61.95 & \textbf{94.64} & \textbf{81.60} \\
\rowcolor{black!4} \hspace{1em}+ ChartAlign & 0.4B+122.1B & \textbf{89.06} & 90.23 & \textbf{89.64} & 79.65 & \textbf{63.72} & 94.40 & 81.52 \\
\addlinespace[3pt]
Qwen3.5-397B-A17B~\cite{qwen2026qwen35} & 0.4B+396.4B & 80.27 & 91.03 & 85.65 & 80.09 & 60.62 & 95.28 & 83.44 \\
\rowcolor{black!4} \hspace{1em}+ ChartAlign & 0.4B+396.4B & \textbf{89.72} & \textbf{91.05} & \textbf{90.39} & \textbf{81.86} & \textbf{62.83} & \textbf{95.52} & \textbf{83.68} \\
\addlinespace[3pt]
DeepSeek-V4.1-Flash~\cite{deepseekai2026deepseekv41flash} & 0.4B+748.6B & 75.11 & 88.18 & 81.64 & \textbf{77.88} & 50.00 & 95.12 & \textbf{80.24} \\
\rowcolor{black!4} \hspace{1em}+ ChartAlign & 0.4B+748.6B & \textbf{87.78} & \textbf{88.26} & \textbf{88.02} & 76.99 & \textbf{51.33} & \textbf{95.28} & 79.76 \\
\addlinespace[3pt]
InternVL3.5-8B~\cite{wang2025internvl3_5} & 0.3B+8.2B & 73.67 & 85.01 & 79.34 & 65.49 & 40.27 & 95.04 & 78.56 \\
\rowcolor{black!4} \hspace{1em}+ ChartAlign & 0.3B+8.2B & \textbf{82.93} & \textbf{85.22} & \textbf{84.08} & \textbf{67.26} & \textbf{45.58} & \textbf{95.12} & 78.56 \\
\midrule

\multicolumn{9}{l}{\textbf{Specialized Chart Understanding Models}} \\ \midrule
MatCha-PlotQA \cite{liu-etal-2023-matcha} & 92M+190M & 28.99 & 40.44 & 34.72 & 13.72 & 9.73 & 29.44 & 18.72 \\
ChartLlama \cite{han2023chartllama} & 0.3B+13.0B & 32.61 & 42.71 & 37.66 & 34.96 & 21.68 & 97.36 & 65.28 \\
\addlinespace[3pt]
TinyChart \cite{zhang-etal-2024-tinychart} & 0.4B+2.8B & 42.57 & 68.10 & 55.34 & 41.59 & 26.55 & \textbf{94.24} & \textbf{59.36} \\
\rowcolor{black!4} \hspace{1em}+ ChartAlign & 0.4B+2.8B & \textbf{65.28} & \textbf{68.34} & \textbf{66.81} & \textbf{44.25} & \textbf{29.20} & 94.08 & 59.20 \\
\addlinespace[3pt]
ChartInstruct \cite{masry-etal-2024-chartinstruct} & 74M+6.8B & 36.47 & 59.16 & 47.82 & 29.20 & 16.81 & 69.92 & \textbf{29.92} \\
\rowcolor{black!4} \hspace{1em}+ ChartAlign & 74M+6.8B & \textbf{54.93} & \textbf{59.40} & \textbf{57.16} & \textbf{32.30} & \textbf{20.35} & \textbf{70.00} & 29.44 \\
\addlinespace[3pt]
ChartMLLM \cite{chartmllm} & 1.2B+13.0B & 49.60 & 73.22 & 61.41 & \textbf{71.24} & 38.50 & 93.20 & \textbf{65.44} \\
\rowcolor{black!4} \hspace{1em}+ ChartAlign & 1.2B+13.0B & \textbf{70.79} & \textbf{73.94} & \textbf{72.36} & 66.37 & \textbf{45.13} & \textbf{93.36} & 65.12 \\
\bottomrule
\end{tabularx}
\endgroup
\end{table*}

\section{Experiments}

\subsection{Implementation Details}
\label{sec:implementation}
Our default schedule uses two passes over the $M=7,844$ same-label pairs from 3,922 training sources, accumulating four pairs per update for 3,922 updates.
We use AdamW with learning rate $5\times10^{-6}$, zero weight decay, gradient clipping at 1, and seed 42.
Each model can be adapted on a single RTX 4090.
Official and adapted checkpoints use identical language weights, inference precision, prompts, official preprocessing (including InternVL dynamic tiling), and greedy decoding within each comparison.
The large Qwen models use FP8 language weights and DeepSeek uses IQ3\_XXS, with BF16 visual weights.
Table~\ref{tab:main_results} separates vision-tower parameters from all other parameters, including the connector and MoE experts.

\subsection{Dataset}

Following the pipeline introduced in Section~\ref{sec:generation}, we developed \dataname{}, which contains 4,616 underlying chart specifications across four primary chart types: bar chart (2,716), pie chart (900), line chart (500), and scatter plot (500).
We split \dataname{} into non-overlapping training (3,922 specifications) and test (694 specifications) sets.
Each chart includes variations based on two factors: visual presentation style (standard, pictorial) and the presence or absence of numerical data labels.

For downstream evaluation, we use the stored data tables as Chart2Table targets and generate ChartQA questions using multiple templates tailored to each chart type.
These templates cover numerical value extraction, extreme value identification, and distribution analysis.

We use external benchmarks to assess standard-chart performance retention and transfer to real pictorial charts.
Specifically, we use ChartQA~\cite{masry-etal-2022-chartqa}, a widely used benchmark, to assess performance on standard chart understanding.
We also collect WildPictorials from Vistylist~\cite{shi2023supporting} and the internet to evaluate pictorial chart understanding.
It contains 112 underlying charts, each evaluated with and without numerical data labels.
To ensure quality and credibility, we perform manual screening and annotation verification to remove ambiguous or low-quality pictorial charts.
All models in Table~\ref{tab:main_results} are evaluated on the same test sets: 3,756 questions per ChartPairs visual style (1,878 with and 1,878 without numerical data labels) and all 2,500 ChartQA test questions (1,250 Human and 1,250 Augmented).
WildPictorials contains 226 questions per label condition.
For \modelname{} and its feature-alignment ablations, ChartQA training images provide same-image feature retention only. Their questions and answers are not used.
The separately trained visual QA-SFT baseline uses answers from both ChartPairs and ChartQA.\looseness=-1

\subsection{Baseline Methods}
We compare general-purpose and chart-specialized models across scales.
LLaVA-HR-7B/13B~\cite{luo2025feast} and LLaVA-1.6-13B~\cite{liu2024llavanext} provide high-resolution baselines.
Qwen3.5-9B, 122B-A10B, and 397B-A17B~\cite{qwen2026qwen35} cover dense and sparse scaling, while DeepSeek-V4.1-Flash~\cite{deepseekai2026deepseekv41flash} and InternVL3.5-8B~\cite{wang2025internvl3_5} test other model families.

Among specialized models, MatCha-PlotQA~\cite{liu-etal-2023-matcha} represents derendering and mathematical pretraining, while ChartLlama~\cite{han2023chartllama}, ChartInstruct~\cite{masry-etal-2024-chartinstruct}, and ChartMLLM~\cite{chartmllm} use chart-focused instruction tuning.
TinyChart~\cite{zhang-etal-2024-tinychart} combines program-of-thoughts learning with visual token merging.
These models assess whether prior chart training already addresses pictorial reading difficulties.
Table~\ref{tab:main_results} pairs official and adapted models.
The smaller Qwen3.5-9B supports controlled QA-SFT, MMD, and component comparisons.

\subsection{Evaluation Metrics}

We evaluate model performance using established metrics for the ChartQA and Chart2Table tasks.

\noindent\textbf{ChartQA Metric}. For the ChartQA task, we employ Relaxed Accuracy as our primary evaluation metric following \cite{masry-etal-2022-chartqa, plotqa}.
Non-numeric answers use exact string matching after conversion to lowercase.
Percentage answers are standardized to a 0-100 scale.
For all models and ChartPairs conditions, numerical answers are considered correct if the prediction falls within 10\% of the gold answer, \ie, $|y - \hat{y}|/|y| \leq 0.1$.
This tolerance accommodates visual estimation from pictorial marks without numerical data labels.
ChartQA and WildPictorials use a 5\% numerical tolerance for all models.
For ChartPairs, Pictorial and Standard average equally sized conditions with and without numerical data labels. Avg. is their mean.

\noindent\textbf{Chart2Table Metric}.
We report DePlot Relative Mapping Similarity F1 (RMS-F1)~\cite{liu-etal-2023-deplot} with numerical tolerance 0.1 and text threshold 0.5.
Pie values are normalized to the same 0--100 scale. Empty or truncated outputs receive zero credit.

\begin{table}[t]
\caption{Chart2Table RMS-F1. Bold marks the best score within each evaluation block. Shaded rows denote our adaptation.}
\label{tab:chart2table}
\centering
\small
\begin{tabularx}{\linewidth}{@{}l*{3}{>{\centering\arraybackslash}X}@{}}
\toprule
Model & Pictorial & Standard & Avg. \\ \midrule
Qwen3.5-9B & 71.25 & \textbf{90.90} & 81.07 \\
\rowcolor{black!4} \hspace{1em}+ ChartAlign & \textbf{86.61} & 90.10 & \textbf{88.35} \\
\midrule
ChartMLLM & 48.43 & 78.84 & 63.63 \\
\rowcolor{black!4} \hspace{1em}+ ChartAlign & \textbf{77.46} & \textbf{79.40} & \textbf{78.43} \\
\bottomrule
\end{tabularx}
\end{table}

\subsection{Results}

\noindent\textbf{Chart QA on ChartPairs}.
Pictorial accuracy improves across all eight adapted models (Table~\ref{tab:main_results}), rising from 80.27\% to 89.72\% for Qwen3.5-397B-A17B and from 75.11\% to 87.78\% for DeepSeek.
The gains come primarily from charts without numerical data labels, although specialized models also improve when labels are present.
For Qwen3.5-9B, pictorial accuracy rises from 58.36\% to 82.22\% without labels, while remaining nearly unchanged with labels (93.13\% to 93.29\%).
Standard-chart accuracy is largely preserved, indicating that adaptation primarily narrows the pictorial performance gap.
Tables~\ref{tab:supp_label_qa} and~\ref{tab:supp_chart_types} in the appendix report the full breakdowns by label condition and chart type.

\begin{table*}[t]
\caption{Component ablations and correspondence controls from the official Qwen3.5-9B checkpoint, with the same image order, optimizer, and 3,922 updates. In the two shuffling controls, only the paired teacher image or its target-token positions change. Retention is unchanged. ChartPairs uses 10\% tolerance and external datasets 5\%. Bold marks column maxima, including ties.}
\label{tab:ablation}
\centering
\begingroup
\small
\setlength{\tabcolsep}{4pt}
\renewcommand{\arraystretch}{1.02}
\begin{tabularx}{\linewidth}{l*{7}{>{\centering\arraybackslash}X}}
\toprule
\multirow{2}{*}{Method (Qwen3.5-9B)} & \multicolumn{3}{c}{ChartPairs} & \multicolumn{2}{c}{WildPictorials} & \multicolumn{2}{c}{ChartQA} \\
\cmidrule(lr){2-4}\cmidrule(lr){5-6}\cmidrule(lr){7-8}
& Pictorial & Standard & Avg. & w/ dl & w/o dl & Aug. & Human \\ \midrule
Official & 75.75 & \textbf{88.95} & 82.35 & 72.12 & 49.56 & \textbf{94.40} & 75.76 \\
Global pooled alignment & 77.74 & 88.82 & 83.28 & 72.12 & 51.77 & 94.24 & \textbf{75.92} \\
Spatial alignment w/o retention & \textbf{87.99} & 88.42 & 88.21 & 69.47 & 56.19 & 89.36 & 64.32 \\
Shuffled instance pairs & 54.66 & 88.79 & 71.73 & 67.26 & 46.46 & 94.16 & 75.44 \\
Shuffled target positions & 38.29 & 88.68 & 63.49 & 66.37 & 37.61 & 94.32 & 74.80 \\
\rowcolor{black!4} \modelname{} (full) & 87.75 & 88.87 & \textbf{88.31} & \textbf{73.89} & \textbf{57.08} & \textbf{94.40} & 75.76 \\
\bottomrule
\end{tabularx}
\endgroup
\end{table*}

\begin{table*}[t]
\caption{Training objectives on Qwen3.5-9B, each with 3,922 updates. GPU-hours equal allocated RTX 4090 GPUs multiplied by training hours. Tolerances follow Table~\ref{tab:ablation}. Bold marks the best scores and lowest cost among trained methods.}
\label{tab:training_method_compare}
\centering
\begingroup
\small
\setlength{\tabcolsep}{4pt}
\renewcommand{\arraystretch}{1.02}
\begin{tabularx}{\linewidth}{l*{7}{>{\centering\arraybackslash}X}c}
\toprule
\multirow{2}{*}{Method (Qwen3.5-9B)} & \multicolumn{3}{c}{ChartPairs} & \multicolumn{2}{c}{WildPictorials} & \multicolumn{2}{c}{ChartQA} & \multirow{2}{*}{GPU-hours$\downarrow$} \\
\cmidrule(lr){2-4}\cmidrule(lr){5-6}\cmidrule(lr){7-8}
& Pictorial & Standard & Avg. & w/ dl & w/o dl & Aug. & Human & \\ \midrule
Official & 75.75 & 88.95 & 82.35 & 72.12 & 49.56 & 94.40 & 75.76 & --- \\
Visual QA-SFT & \textbf{89.24} & \textbf{91.64} & \textbf{90.44} & \textbf{76.55} & 44.25 & 94.24 & \textbf{77.84} & 56.52 \\
Global-feature MMD & 85.70 & 88.71 & 87.21 & 74.34 & 55.31 & 94.24 & 75.60 & 5.51 \\
\rowcolor{black!4} \modelname{} & 87.75 & 88.87 & 88.31 & 73.89 & \textbf{57.08} & \textbf{94.40} & 75.76 & \textbf{4.76} \\
\bottomrule
\end{tabularx}
\endgroup
\end{table*}

\noindent\textbf{Chart QA on External Datasets}.
All eight models improve on unlabeled WildPictorials, extending the gains beyond synthetic charts (Table~\ref{tab:main_results}).
Labeled transfer is less consistent: ChartMLLM drops from 71.24\% to 66.37\% despite its unlabeled improvement.
ChartQA stays close to the official checkpoints, changing by at most 0.48 percentage points on Human and 0.24 on Augmented.

\noindent\textbf{Chart2Table Task.}
Table~\ref{tab:chart2table} evaluates 535 bar and pie test charts, excluding line/scatter charts without validated table targets and nine bar charts with missing source tables.
Pictorial RMS-F1 improves from 71.25 to 86.61 for Qwen3.5-9B and from 48.43 to 77.46 for ChartMLLM, extending the benefit to full-table extraction without answer or table supervision during adaptation.
Most gains come from charts without numerical data labels. Standard-chart RMS-F1 changes by $-0.80$ and $+0.56$, respectively.

\begin{figure*}[t]
    \centering
    \includegraphics[width=0.9\linewidth]{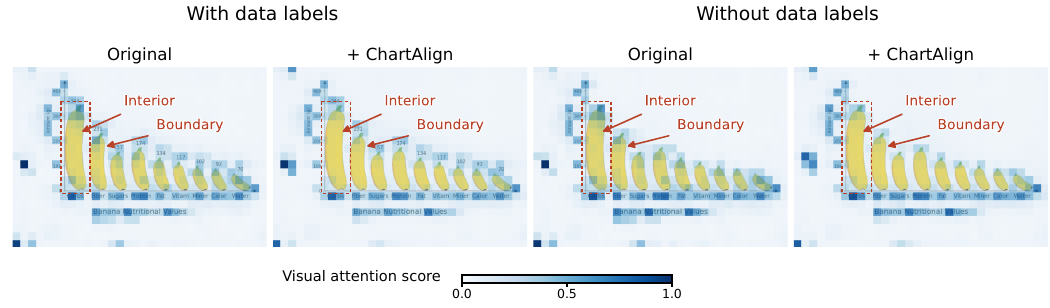}
    \caption{Image-only visual attention in ChartMLLM before and after pictorial alignment. Left: with data labels. Right: without data labels. Dashed boxes enclose the leftmost banana. Arrows indicate interior and boundary regions. Darker blue indicates higher attention.}
    \label{fig:visualization}
\end{figure*}

\noindent\textbf{Single-GPU Adaptation Cost}.
On one RTX 4090, Qwen3.5-9B, 122B-A10B, and 397B-A17B train in 4.76--5.10 hours with peak allocated memory below 10 GiB. DeepSeek takes 7.30 hours and 10.54 GiB.
The similar costs across Qwen scales reflect their comparable visual pathways: a larger language model adds no decoder computation or memory during alignment.

\subsection{Ablation Study}

\noindent\textbf{Spatial Structure and Feature Retention.}
Table~\ref{tab:ablation} compares Qwen3.5-9B variants under the same initialization and training schedule.
Replacing spatial alignment with cosine alignment of pooled image features after the same spatial resampling reduces pictorial accuracy from 87.75\% to 77.74\%, supporting the use of local spatial structure.
Removing retention leaves this accuracy nearly unchanged but lowers ChartQA Human from 75.76\% to 64.32\%.
Pooling removes the explicit spatial layout from the alignment target, whereas spatial targets preserve approximate positional correspondence between paired chart regions.
The retention result shows why pictorial accuracy alone is insufficient to assess adaptation: it can remain high while performance on standard charts deteriorates.

\noindent\textbf{Instance and Spatial Correspondence.}
We shuffle standard-chart partners within chart type, rendering procedure, and label condition, or shuffle target-token positions within each correct pair, keeping retention unchanged (Table~\ref{tab:ablation}).
Pictorial accuracy falls to 54.66\% and 38.29\%, respectively, below the official 75.75\%, while standard-chart scores change much less.
Correct instance and spatial correspondence therefore matter beyond exposure to the teacher features alone.

\noindent\textbf{Comparison with Conventional Training Methods.}
Table~\ref{tab:training_method_compare} matches initialization, trainable visual parameters, updates, and image exposures.
Appendix~\ref{sec:supp_training_recipes} specifies the exposure counts, QA selection, and MMD parameters.
Visual QA-SFT uses ChartPairs and ChartQA answers and backpropagates through the frozen language decoder. MMD replaces paired alignment with four-bandwidth Gaussian-kernel matching of pooled features while retaining the same preservation losses.
SFT achieves higher ChartPairs accuracy and ChartQA Human accuracy, but its unlabeled WildPictorials score is lower (44.25\% versus our 57.08\%). It remains stronger on labeled WildPictorials.
The higher ChartPairs scores therefore do not imply better transfer to unlabeled real-world pictorial charts, where visual QA-SFT also falls below the official checkpoint.
This contrast highlights the need to assess adaptation beyond performance on the training domain.
Our pictorial accuracy approaches SFT (87.75\% versus 89.24\%) at 4.76 versus 56.52 RTX 4090 GPU-hours, avoiding decoder computation during training.
Freezing language weights in visual QA-SFT does not remove the decoder from the training graph: answer-loss gradients must still propagate through it to update the visual parameters.
At hundreds of billions of total parameters, storing the language weights and executing this backward path can make SFT impractical under modest GPU budgets, even when only the visual parameters are optimized.
Sparse models reduce per-token computation, but training still requires the routed expert weights and gradients through the \mbox{active decoder path}.

ChartAlign exploits the available pairing and spatial structure to provide a specific feature target for each pictorial region.
At comparable training cost, it improves over global-feature MMD by 2.05 percentage points on ChartPairs pictorial charts and 1.77 points on unlabeled WildPictorials.
Together with the correspondence controls, these results support using the matched standard chart to guide local visual features while preserving the spatial organization of its data marks.
A single paired example thus supervises a visual representation shared across different numerical queries, without requiring a separate answer annotation for each question.

\subsection{Attention Visualization}

Figure~\ref{fig:visualization} compares ChartMLLM before and after pictorial alignment on the same chart, with and without numerical data labels.
We adapt the visual-attention processing of VLM-Visualizer~\cite{zhang2023vlmvisualizer}. We average attention across heads and the first 22 vision layers, clip each query row at its 25th-largest value, normalize by that value, and average over visual queries.
No question is supplied, and all maps share the same display scale.
See Appendix~\ref{sec:supp_visualization} for details.

The dashed boxes highlight the full leftmost banana. The Interior arrows indicate its interior, while the Boundary arrows point to a contour on a neighboring mark.
Before alignment, elevated scores cover much of the upper interior of the boxed banana. After alignment, this interior response decreases, making the contour relatively more prominent, particularly in the view without numerical labels.
For this height-encoded chart, the contour delimits the mark's vertical extent and is relevant to reading its value against the axis.
The observed change is therefore consistent with emphasizing the geometric structure of the pictorial marks when explicit values are unavailable.

\section{Limitations}
\label{sec:limitations}
ChartAlign emphasizes the quantitative information shared by standard and pictorial charts, but pictorial elements can also convey meaning through object identity, thematic associations, and visual metaphors.
Aligning their representations with standard marks may weaken these meanings when they are not needed for data reading, potentially improving numerical answers at the expense of understanding why a particular object was chosen to represent the data.
Same-image feature retention constrains overall representation drift, but does not explicitly protect these semantic associations.
Our evaluation focuses on chart QA and table extraction, leaving the preservation of pictorial semantics and metaphor understanding an important direction for further study.

The method also relies on approximate spatial correspondence between paired charts, which can be affected by layout differences, visual token merging, and imperfect reconstruction from generated marks.
These factors limit the quality of the alignment targets, particularly for designs not well represented by our construction pipelines.

\section{Conclusion}
ChartAlign separates visual chart adaptation from language-decoder computation.
Paired alignment and official-feature retention enable visual adaptation of large MLLMs on one RTX 4090 using images alone.
Qwen3.5, DeepSeek, and InternVL show substantial pictorial gains, primarily without numerical data labels, with smaller changes on external benchmarks.
The 397B visual pathway also fits on one consumer GPU during training and improves pictorial QA and both WildPictorials conditions.
Controlled 9B ablations support spatial structure for pictorial gains and official-feature retention for preserving external chart QA.
On Qwen3.5-9B, visual QA-SFT achieves higher ChartPairs accuracy, while our method uses fewer GPU-hours and achieves higher unlabeled WildPictorials accuracy.

\FloatBarrier
\clearpage

{\small
\bibliographystyle{ieeenat_fullname}
\bibliography{main}
}

\clearpage
\appendix
\setcounter{figure}{0}
\setcounter{table}{0}
\setcounter{equation}{0}
\renewcommand{\thefigure}{A\arabic{figure}}
\renewcommand{\thetable}{A\arabic{table}}
\renewcommand{\theequation}{A\arabic{equation}}
\renewcommand{\theHfigure}{appendix.\arabic{figure}}
\renewcommand{\theHtable}{appendix.\arabic{table}}
\renewcommand{\theHequation}{appendix.\arabic{equation}}
\raggedbottom
\section{Code}

The ancillary files include training, chart QA inference, and evaluation code for Qwen3.5-9B.
A small demo subset supports running the code and inspecting the data format.
Full datasets and model weights are not bundled.

\section{Details of Data Construction}

We construct paired standard and pictorial bar, pie, line, and scatter charts, each with and without numerical data labels.
Below, we detail the pictorial-to-standard (P2S) and standard-to-pictorial (S2P) construction procedures.

\subsection{Height-to-quantity Bar Chart}

\begin{figure*}[t]
    \centering

    \includegraphics[width=\linewidth]{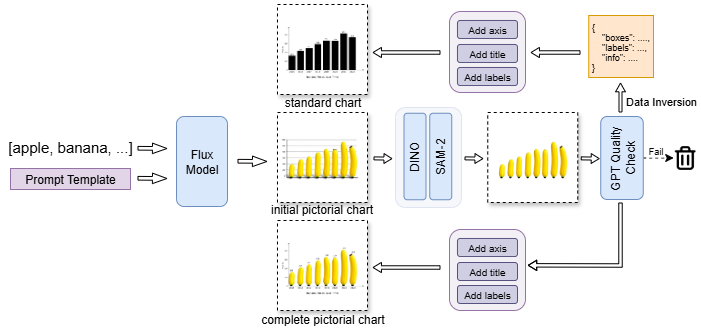}
    \caption{Generation pipeline for height-to-quantity bar charts.}
    \label{fig:pipeline_1}
\end{figure*}
In a height-to-quantity bar chart, the height of the pictorial object is proportional to the value it encodes.
The P2S pipeline (Fig.~\ref{fig:pipeline_1}) starts by generating pictorial chart prototypes with FLUX.1-schnell~\cite{flux2024} using the following prompt:
\begin{tcolorbox}[colback=lightblue!5!white,colframe=lightblue!75!black,title=Generation Prompt,breakable]
Create a bar chart representation using varying height of \texttt{\{item\_name\}}. Ensure that the bottoms of all \texttt{\{item\_name\}} are aligned on a single line. All \texttt{\{item\_name\}} are in the same width. The generated output should not include any actual bar graphics in the shape of rectangle. The gap between each \texttt{\{item\_name\}} should be clear.
\end{tcolorbox}

The item names are sampled from object categories including the following:
\begin{itemize}
    \item Human designed objects (e.g., pasta, plane, train, battery)
    \item Fruits (e.g., banana, apple, orange, grape)
    \item Daily objects (e.g., bottle, cup, plate, spoon)
    \item Buildings (e.g., skyscrapers, houses, churches, towers)
    \item Vegetables (e.g., carrots, tomatoes, potatoes, broccoli)
    \item Plants (e.g., oak, pine, maple, birch)
\end{itemize}

After obtaining the initial pictorial chart, we extract the visual objects using a two-stage segmentation method.
First, we utilize Grounding DINO~\cite{liu2023grounding} to detect and localize objects using their names as prompts, obtaining bounding boxes for each element. Subsequently, we apply SAM-2~\cite{ravi2024sam2} to perform pixel-precise segmentation on each cropped image within these bounding boxes.

However, sometimes the extracted visual objects are of low quality, which can be due to issues in both the generation stage (overlapping or unclear objects) and the extraction stage (imprecise masks).
To address this issue, we use GPT-4o-mini to check the quality of the extracted objects and directly discard the ones that fail to pass the quality check. The prompt for the quality check is:
\begin{tcolorbox}[colback=lightyellow!5!white,colframe=lightyellow!75!black,title=Quality Check Prompt,breakable]
  You are an image evaluation model. For each image provided, assess the following criteria:

  Is the image visible without obvious missing, cropped, or obscured parts?

  If the image satisfies the conditions, respond with "Yes". Otherwise, respond with "No". Provide only a single-word answer: Yes or No.
\end{tcolorbox}

Based on the extracted objects, we can generate pictorial chart variants by adding the coordinate system and (optional) numerical data labels.
To establish the coordinate system, we define the bottom line of the bounding boxes as the x-axis and the leftmost edge of the leftmost bounding box as the y-axis. The y-axis scale is set to a 1:1 pixel-to-value ratio for precise height representation. For the corresponding standard chart variants, we first arrange all bounding boxes with equal width and align them along the baseline. Finally, we render the bounding boxes with appropriate colors and add (optional) numerical data labels.

\subsection{Icon-filled Bar Chart}
\begin{wrapfigure}{l}{0.40\columnwidth}
        \centering
    \includegraphics[width=\linewidth]{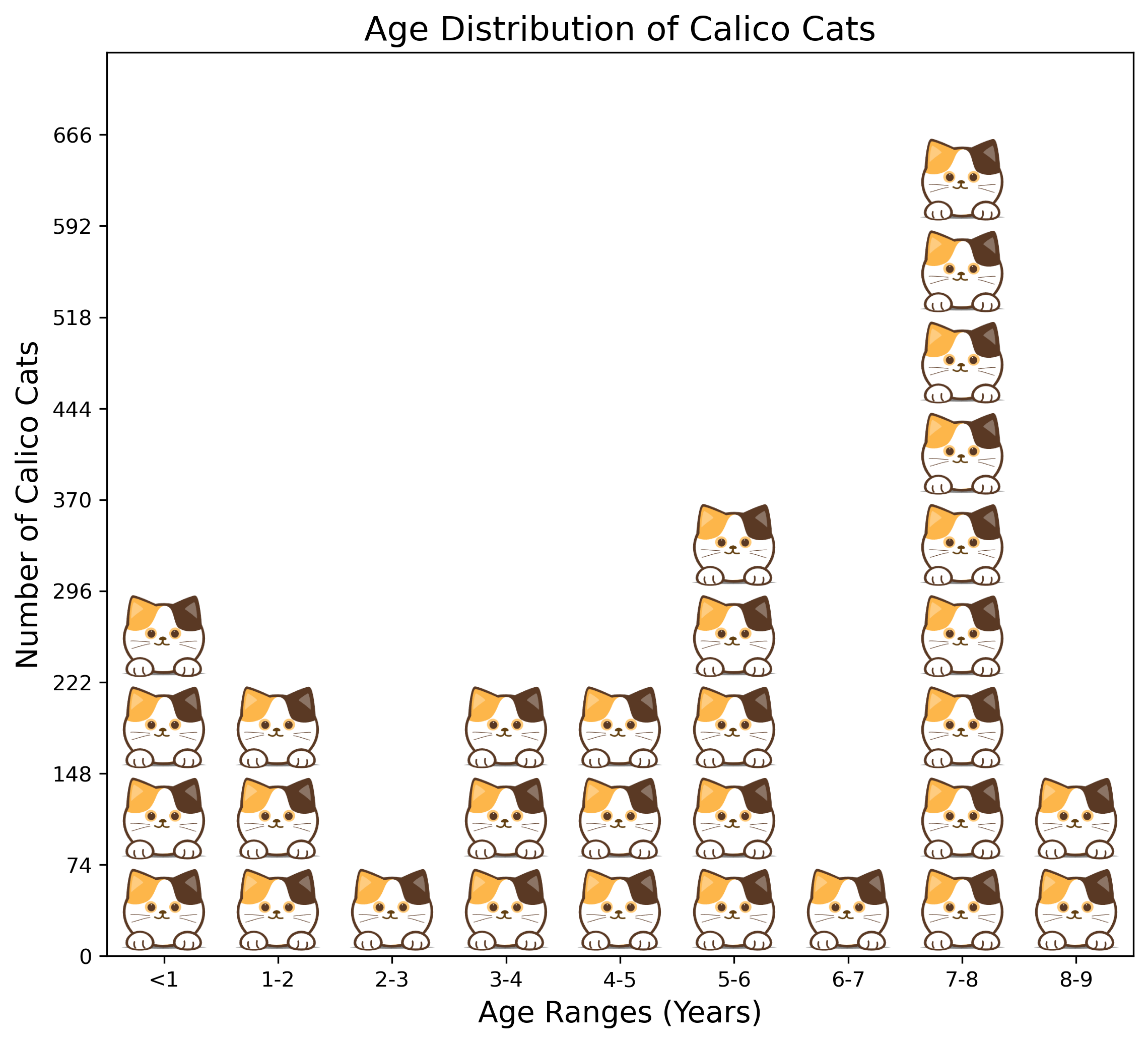}
    \end{wrapfigure}
An icon-filled bar chart uses small multiples of icons to fill the rectangular bar in a standard bar chart.
We construct these charts through S2P using standard charts and their structured metadata from ChartCards~\cite{chartcards}.
To match the pictorial content to the chart's subject, we retrieve icons from a library of over 500 icons from Iconfont, using CLIP cosine similarity between the chart title/category text and candidate icon images.
Following Shi~\etal{}~\cite{shi2023supporting}, we replace bars with vertically stacked icons whose number is determined by the data value. Aligning the stacks with the y-axis scale preserves the quantitative encoding while introducing pictorial content.

\Needspace{12\baselineskip}
\subsection{Icon-filled Pie Chart}
\begin{wrapfigure}{r}{0.40\columnwidth}
        \centering
    \includegraphics[width=\linewidth]{figs/icon-filled_pie.png}
    \end{wrapfigure}
The icon-filled pie chart follows the same concept as the icon-filled bar chart, except it uses small thematic icons to fill each sector rather than bars.
We tile icons within each sector and clip them to its boundary. This changes the visual texture while retaining the sector geometry that encodes the data.

\subsection{Icon-replaced Pipelines}

\begin{figure*}[t]
    \centering
    \includegraphics[width=\linewidth]{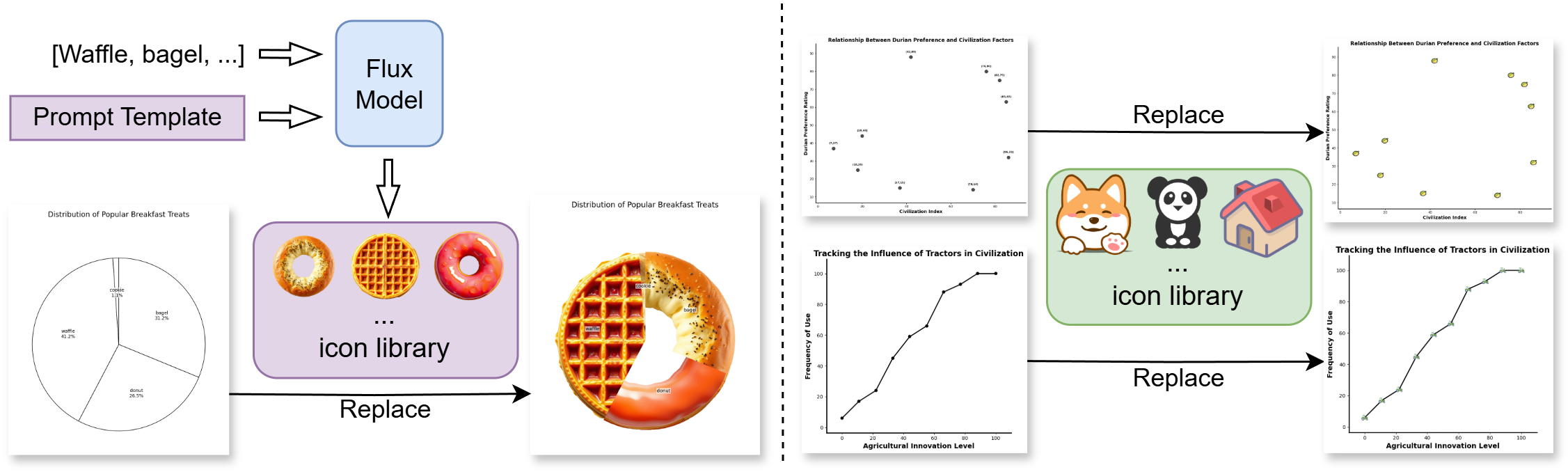}
    \caption{Left: Generation pipeline of icon-replaced pie chart. Right: Generation pipeline of icon-replaced line chart and scatter plot.}
    \label{fig:pipeline_2}
\end{figure*}

In an icon-replaced pie chart (Fig.~\ref{fig:pipeline_2}, left), we replace the sectors with pictorial icons that are precisely clipped to maintain the original sector geometries.
Specifically, we use Flux to generate initial circular pictorial objects using the prompt:
\begin{tcolorbox}[colback=lightblue!5!white,colframe=lightblue!75!black,title=Generation Prompt,breakable]
  A perfectly round \texttt{\{item\_name\}} centered on a transparent background, with vibrant and realistic details. Ensure the entire \texttt{\{item\_name\}} is fully contained within the circular shape, with no parts extending beyond the round boundary. high-resolution.
\end{tcolorbox}

The item names are sampled from object categories including the following:

\begin{itemize}
    \item Sports balls (e.g., basketball, volleyball, tennis ball, ping pong ball, soccer ball, golf ball)
    \item Food items (e.g., pizza, pie, pancake, cookie, donut, bagel, waffle)
    \item Instruments (e.g., clock, watch, speedometer, gauge, sundial)
    \item Metal objects (e.g., coin, medal, badge, button, ring, washer)
    \item Tableware (e.g., plate, bowl, saucer, teacup, coaster, platter)
    \item Fruits and vegetables (e.g., orange, apple, tomato, peach, grapefruit, plum, tangerine)
\end{itemize}

Then, we employ Grounding DINO~\cite{liu2023grounding} to detect and localize objects using their names as prompts, obtaining precise bounding boxes and then determining the center point and radius of each circular object.

After obtaining the pictorial objects, we start constructing the standard pie chart and the variants.
We first simulate original data and titles based on the higher-level category of \texttt{item\_name} (e.g., sports balls). Each data point corresponds to a specific sub-category within that group (e.g., basketball). We then construct a standard pie chart using this data, and systematically replace each sector with its corresponding cropped pictorial object, ensuring visual consistency and thematic relevance.

For icon-replaced scatter plots, we retrieve thematic icons through the S2P procedure and place them at the original data coordinates, adjusting their sizes for visibility (Fig.~\ref{fig:pipeline_2}, right).

The icon-replaced line chart is generated in a similar way by replacing the points in the line chart with pictorial objects.

\section{Detailed Statistics of \dataname{}}

\begin{table*}[t]
\centering
\small
\setlength{\tabcolsep}{4pt}
\begin{minipage}{0.48\textwidth}
\centering
\caption{Chart specifications by rendering subtype}
\label{tab:image_stats}
\begin{tabular}{lc}
\toprule
\textbf{Rendering Subtype} & \textbf{Count} \\
\midrule
Height-to-quantity Bar Chart & 1629 \\
Icon-filled Bar Chart & 1087 \\
Icon-replaced Pie Chart & 180 \\
Icon-filled Pie Chart & 720 \\
Icon-replaced Scatter Plot & 500 \\
Icon-replaced Line Chart & 500 \\
\midrule
\textbf{Total} & 4616 \\
\bottomrule
\end{tabular}
\end{minipage}
\hfill
\begin{minipage}{0.48\textwidth}
\centering
\caption{Statistics of question types}
\label{tab:question_stats}
\begin{tabular}{lc}
\toprule
\textbf{Question Type} & \textbf{Count} \\
\midrule
Value Retrieval & 7875 \\
Extreme Value & 3618 \\
Line Extreme Value & 500 \\
Scatter Distribution & 500 \\
\midrule
\textbf{Total} & 12493 \\
\bottomrule
\end{tabular}
\end{minipage}
\end{table*}

\dataname{} contains \textbf{4,616} underlying chart specifications across \textbf{four} primary chart types and \textbf{six} rendering subtypes, with \textbf{12,493} base questions in \textbf{four} QA categories. Tables~\ref{tab:image_stats} and~\ref{tab:question_stats} cover both training and test splits before expansion into the four style/label variants. The questions focus on basic chart reading with limited reasoning.
\section{Qualitative Improvements on \dataname{}}
Selected examples where \modelname{} corrects Qwen3.5-9B on pictorial charts without numerical data labels.

\begin{tcolorbox}[colback=lightblue!5!white,colframe=lightblue!75!black,title={Case 1: Height-to-quantity Bar Chart}]
\begin{center}
\centering
\includegraphics[width=0.96\linewidth,height=1.65in,keepaspectratio]{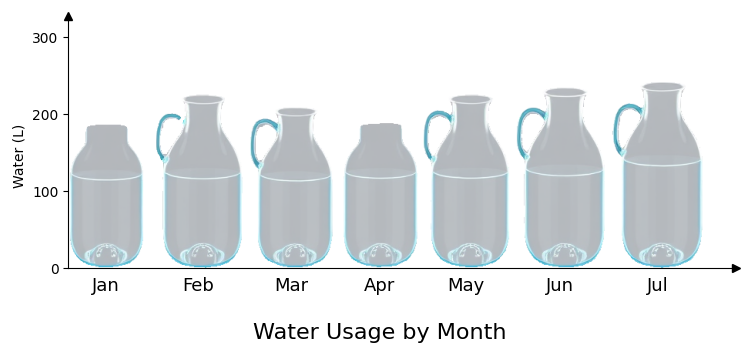}
\end{center}
\small\raggedright
\textbf{Question:} What is the water usage in March?\par\medskip
\textbf{Ground truth:} 210\par\medskip
\textbf{Qwen3.5-9B:} 120\par\smallskip
\textbf{+ \modelname{}:} 210
\end{tcolorbox}

\begin{tcolorbox}[colback=lightblue!5!white,colframe=lightblue!75!black,title={Case 2: Icon-replaced Pie Chart}]
\begin{center}
\centering
\includegraphics[width=0.96\linewidth,height=1.65in,keepaspectratio]{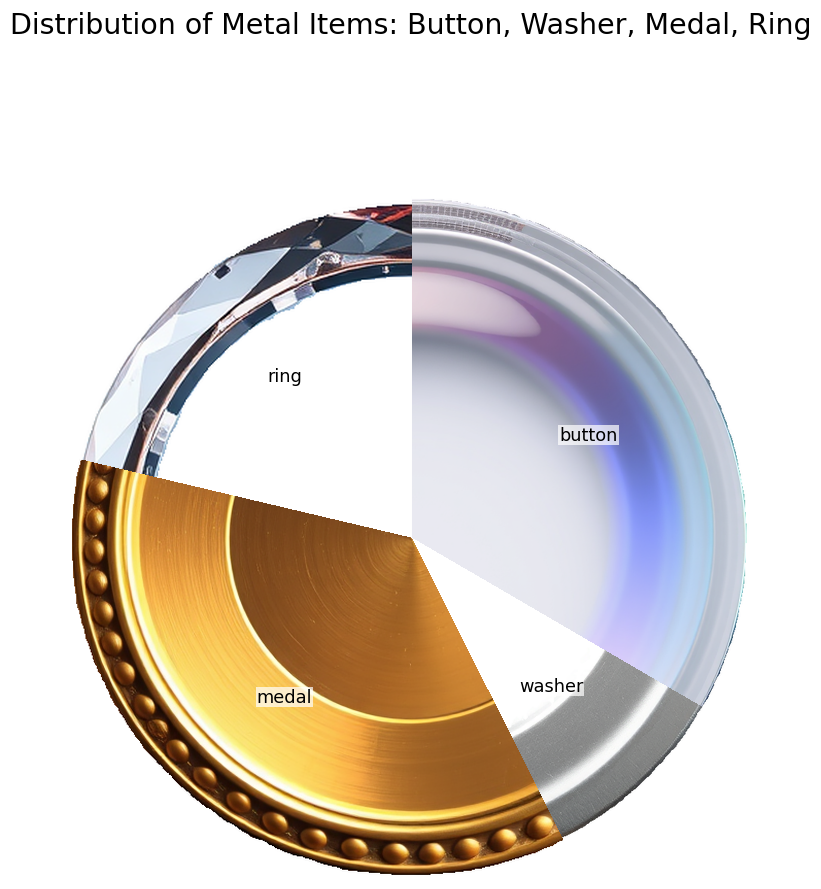}
\end{center}
\small\raggedright
\textbf{Question:} Which category has the largest percentage in the pie chart?\par\medskip
\textbf{Ground truth:} medal\par\medskip
\textbf{Qwen3.5-9B:} button\par\smallskip
\textbf{+ \modelname{}:} medal
\end{tcolorbox}

\begin{tcolorbox}[colback=lightblue!5!white,colframe=lightblue!75!black,title={Case 3: Icon-filled Bar Chart}]
\begin{center}
\centering
\includegraphics[width=0.96\linewidth,height=1.65in,keepaspectratio]{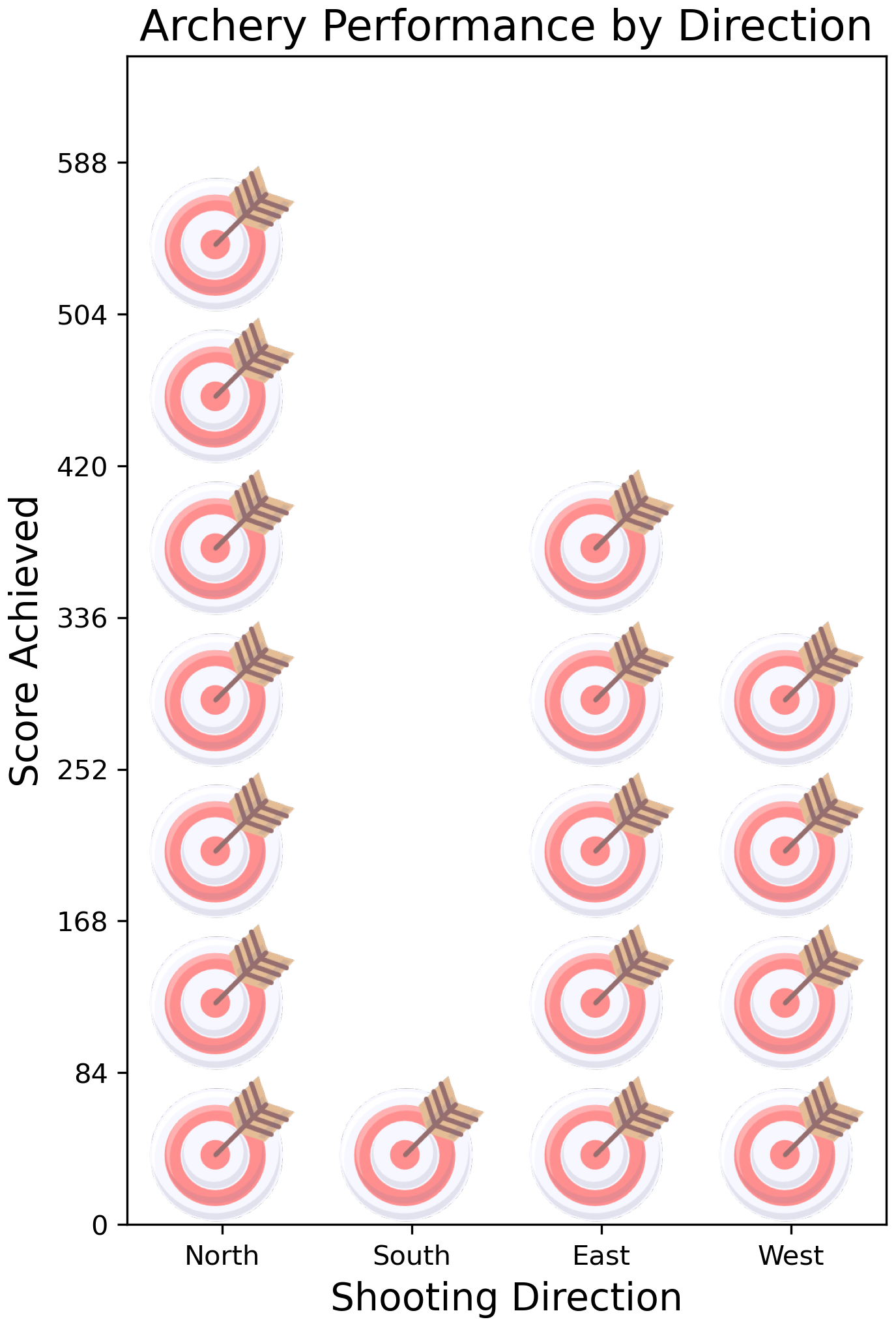}
\end{center}
\small\raggedright
\textbf{Question:} What score was achieved in the West shooting direction?\par\medskip
\textbf{Ground truth:} 336\par\medskip
\textbf{Qwen3.5-9B:} 84\par\smallskip
\textbf{+ \modelname{}:} 336
\end{tcolorbox}

\begin{tcolorbox}[colback=lightblue!5!white,colframe=lightblue!75!black,title={Case 4: Icon-filled Pie Chart}]
\begin{center}
\centering
\includegraphics[width=0.96\linewidth,height=1.65in,keepaspectratio]{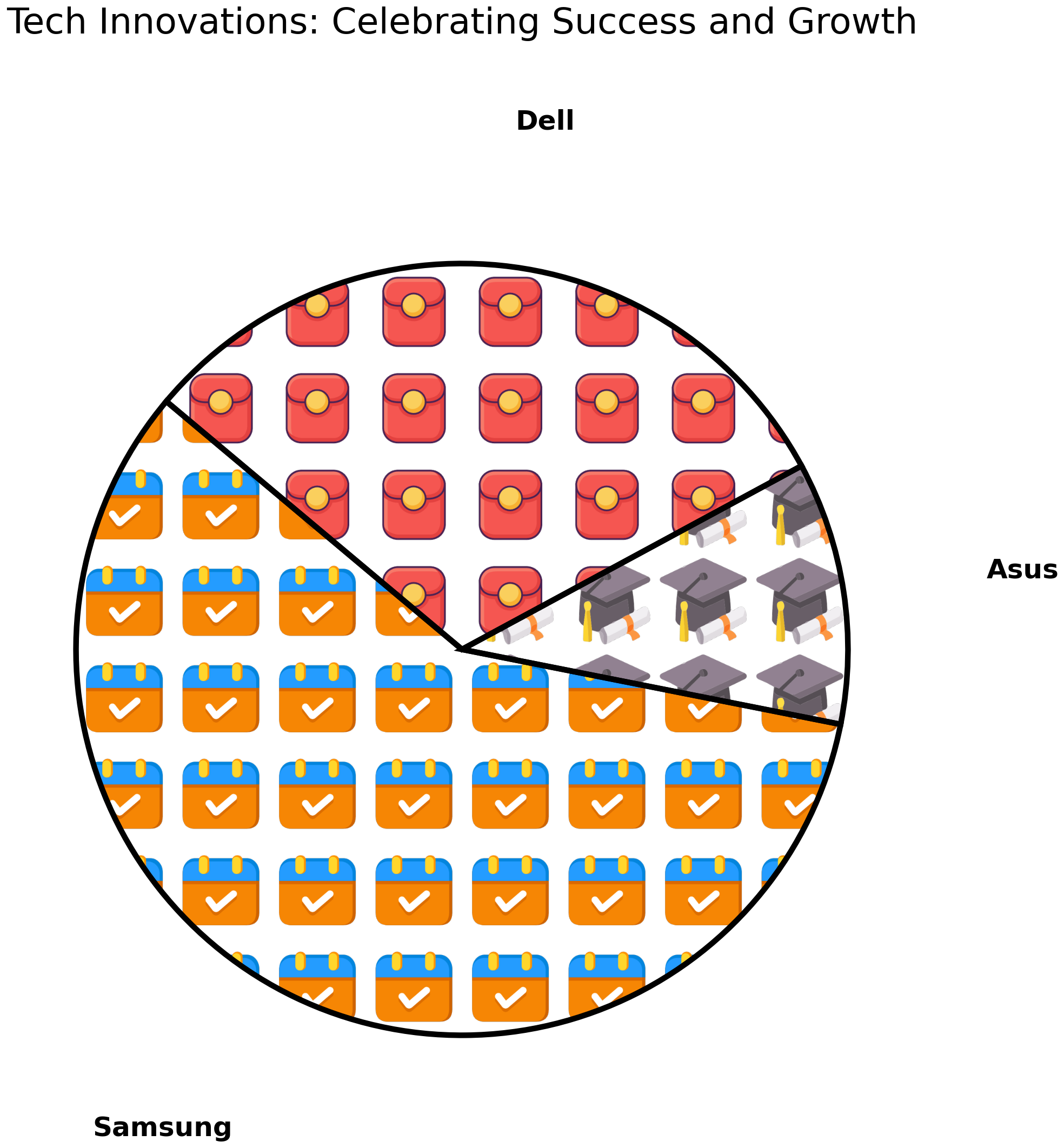}
\end{center}
\small\raggedright
\textbf{Question:} Which company stands out with the highest value in this pie chart?\par\medskip
\textbf{Ground truth:} Samsung\par\medskip
\textbf{Qwen3.5-9B:} Dell\par\smallskip
\textbf{+ \modelname{}:} Samsung
\end{tcolorbox}

\begin{tcolorbox}[colback=lightblue!5!white,colframe=lightblue!75!black,title={Case 5: Icon-replaced Scatter Plot}]
\begin{center}
\centering
\includegraphics[width=0.96\linewidth,height=1.65in,keepaspectratio]{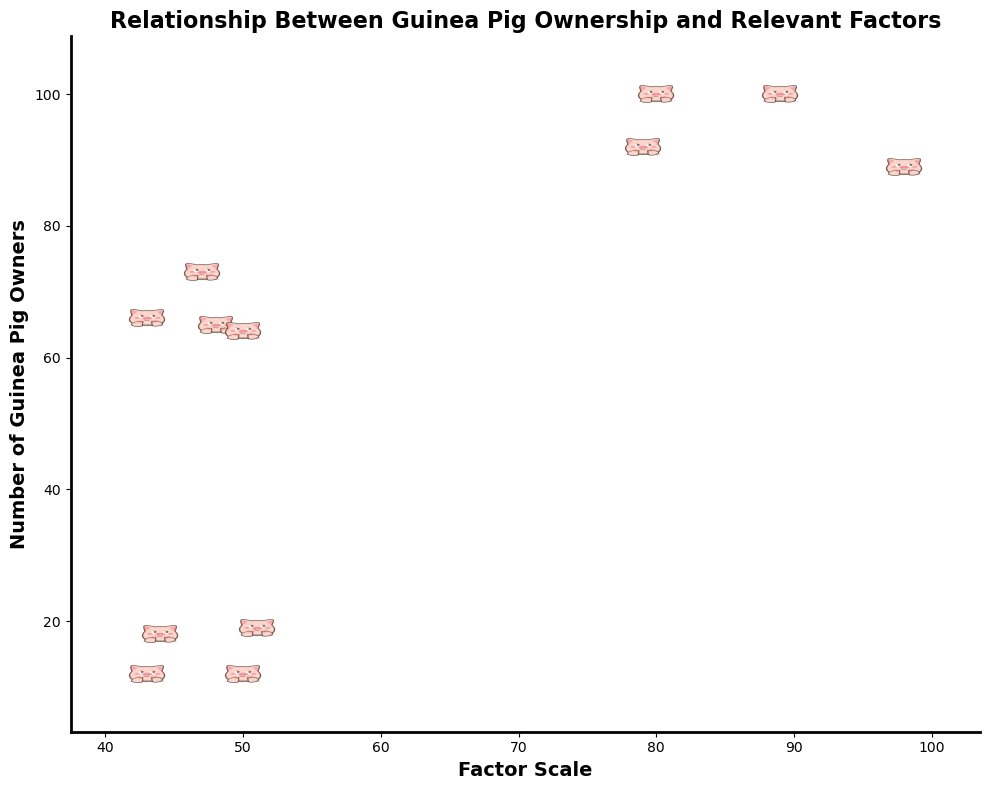}
\end{center}
\small\raggedright
\textbf{Question:} What is the number of Guinea Pig owners at the factor scale of 43?\par\medskip
\textbf{Ground truth:} 12\par\medskip
\textbf{Qwen3.5-9B:} 66\par\smallskip
\textbf{+ \modelname{}:} 12
\end{tcolorbox}

\begin{tcolorbox}[colback=lightblue!5!white,colframe=lightblue!75!black,title={Case 6: Height-to-quantity Bar Chart}]
\begin{center}
\centering
\includegraphics[width=0.96\linewidth,height=1.65in,keepaspectratio]{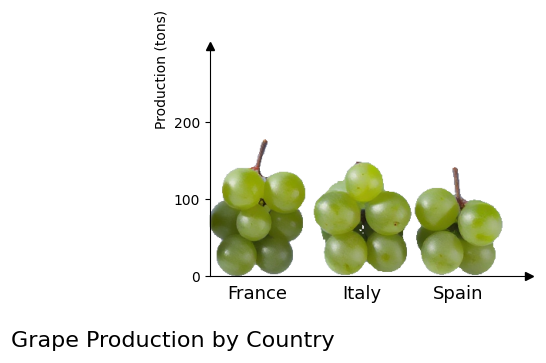}
\end{center}
\small\raggedright
\textbf{Question:} Which country has the highest grape production?\par\medskip
\textbf{Ground truth:} France\par\medskip
\textbf{Qwen3.5-9B:} Italy\par\smallskip
\textbf{+ \modelname{}:} France
\end{tcolorbox}

\section{Visualization Methodology}
\label{sec:supp_visualization}

We detail the image-only attention processing used for Fig.~\ref{fig:visualization}.
We process the same chart with and without numerical data labels using ChartMLLM before and after \modelname{}.
The maps are computed from visual self-attention without a question or generated response.

\noindent\textbf{Attention aggregation.}
We extract attention from the CLIP transformer branch of ChartMLLM's visual encoder, which operates on a $32\times32$ grid of image tokens.
For each layer, we average its 16 attention heads and normalize each query row to sum to one.
Let $A^{(\ell)}\in\mathbb{R}^{N_{\mathrm{img}}\times N_{\mathrm{img}}}$ denote this matrix, where $N_{\mathrm{img}}=1024$ and entry $(i,j)$ measures attention from query token $i$ to key token $j$.
We average the first 22 of the 24 transformer layers:
\begin{equation}
    \bar{A}=\frac{1}{22}\sum_{\ell=1}^{22}A^{(\ell)}.
\end{equation}

\noindent\textbf{Clipping and spatial projection.}
For each query row $i$, let $\tau_i$ be its 25th-largest value in $\bar{A}$.
We cap entries at this threshold, divide by the threshold, and average across queries to obtain the score of each spatial token:
\begin{equation}
    s_j=\frac{1}{N_{\mathrm{img}}}\sum_{i=1}^{N_{\mathrm{img}}}
    \frac{\min(\bar{A}_{ij},\tau_i)}{\max(\tau_i,10^{-12})}.
\end{equation}
This clipping limits the influence of a few extreme entries on the displayed contrast.
We reshape the scores into a $32\times32$ map and resize it to the chart image using nearest-neighbor interpolation.
All four panels use the same processing, a fixed blue color scale over $[0,1]$, and overlay opacity $0.3+0.7s_j$.
Darker blue indicates a higher processed attention score.
The dashed boxes and arrows mark the same image locations across panels to facilitate comparison of the interiors and boundaries of pictorial marks.

\section{Controlled Training Recipes}
\label{sec:supp_training_recipes}

\noindent\textbf{Model-specific settings.}
Qwen training uses its processor with a maximum image area of 200,704 pixels.
DeepSeek training uses its official image loader, a maximum image-span budget of 128 tokens, and native $3\times3$ visual downsampling.
InternVL training uses one official $448\times448$ tile and the native $16\times16$ output grid.
ChartInstruct uses its native 512-pixel input and token selection, while TinyChart uses its native 768-pixel input and a $54\times54$ patch grid for alignment.
For TinyChart, each projected merged-token feature is assigned back to its constituent patch positions before alignment, while inference retains the native merged tokens.
ChartMLLM uses its native 1024-pixel input and $32\times32$ output grid.
ChartMLLM uses a shorter schedule of 981 updates, distributed over two RTX 4090 GPUs.
Its effective batch size, optimizer settings, and loss weights follow the default recipe.

\noindent\textbf{Matched training-objective comparison.}
We detail the Qwen3.5-9B comparison in Table~\ref{tab:training_method_compare}.
All methods start from the same official checkpoint and update the complete vision tower and projector, keeping the language parameters fixed.
They share the optimizer settings in Section~\ref{sec:implementation}, a constant learning rate, and the same image preprocessing with a maximum area of 200,704 pixels.

\noindent\textbf{Image exposure.}
Each of the 3,922 training chart sources supplies two standard--pictorial pairs, one with and one without numerical data labels.
We shuffle these 7,844 pairs for each of two passes and associate each pair with two ChartQA training images.
ChartQA images are drawn in shuffled cycles from 18,307 training images after excluding exact test-image duplicates.
Each update accumulates four pairs and their eight ChartQA images, giving 16 image exposures per update and 62,752 over 3,922 updates.
An exposure counts one scheduled image occurrence in the student objective, including repeated images but excluding teacher forwards and feature recomputation.
All methods use the same scheduled image sequence.

\noindent\textbf{Visual QA-SFT.}
For each ChartPairs source, we identify QA annotations shared by all four renderings: standard and pictorial charts, each with and without numerical data labels.
In each pass, one QA is selected deterministically using a seeded hash of the source, pass, and question, and used for all four renderings.
For each ChartQA image occurrence, one annotation is selected by the same hash-based procedure over its available Human and Augmented training annotations, without balancing the two subsets.
Thus, each scheduled image contributes one QA example rather than all of its questions.
We preserve the supplied answers and units and minimize cross-entropy over answer tokens, including the end-of-answer token, with prompt tokens excluded.
The loss is averaged over answer tokens within each example and then equally over the 16 examples per update.
Gradients propagate through the frozen language decoder to the trainable visual pathway.
Feature-alignment methods use the same scheduled images without their questions or answers.

\noindent\textbf{Global-feature MMD.}
We replace the spatial cosine term with Gaussian-kernel maximum mean discrepancy (MMD), retaining the same-image losses and their weights from the main method.
For each update, $a_i$ and $b_i$ are the spatially averaged projected features of student pictorial and frozen official standard images, respectively, for $i=1,\ldots,4$.
Pooling uses each image's native token grid, without feature normalization.
Let $h$ be the median positive squared Euclidean distance among the eight pooled features, detached from the gradient and bounded below by $10^{-6}$.
We use $h=1$ when all distances are zero and sum four kernels:
\begin{equation}
 k(a,b)=\sum_{c\in\{0.5,1,2,4\}}
 \exp\!\left(-\frac{\lVert a-b\rVert_2^2}{2ch}\right).
\end{equation}
The biased empirical estimator includes diagonal terms:
\begin{equation}
\begin{aligned}
\mathcal L_{\mathrm{MMD}}=\frac{1}{16}\sum_{i,j=1}^{4}
\big[&k(a_i,a_j)+k(b_i,b_j)\\
&-2k(a_i,b_j)\big].
\end{aligned}
\end{equation}
Its coefficient is 1, matching the replaced alignment term.
We compute the joint four-pair feature gradient and recompute individual visual forwards for backpropagation to reduce memory use while preserving this objective.

\section{Results by Label Condition and Chart Type}
\label{sec:supp_chart_types}
\label{sec:supp_label_results}

Table~\ref{tab:main_results} averages the equally sized conditions with and without numerical data labels for each visual style.
We report these conditions separately here to show where gains and regressions occur.

\subsection{Chart QA}
Table~\ref{tab:supp_label_qa} gives the condition-level results underlying Table~\ref{tab:main_results}.
For Qwen3.5-122B-A10B, the official model scores 93.45\% on both labeled styles, but without labels it scores 87.49\% on standard charts and 64.75\% on pictorial charts.
ChartAlign raises the latter to 84.29\%, while labeled pictorial accuracy changes to 93.82\%.
The larger gains without numerical data labels are shared by all eight adapted models, while chart-specialized models also improve substantially when labels are present.

\begin{table*}[t]
\caption{ChartPairs QA accuracy (\%) by numerical-label condition, at 10\% numerical tolerance. ``dl'' denotes numerical data labels. Each condition contains 1,878 questions. Bold marks the higher score within each model pair (ties unbolded).}
\label{tab:supp_label_qa}
\centering
\begingroup
\small
\setlength{\tabcolsep}{5pt}
\renewcommand{\arraystretch}{1.06}
\begin{tabularx}{\textwidth}{l*{4}{>{\centering\arraybackslash}X}}
\toprule
\multirow{2}{*}{Model} & \multicolumn{2}{c}{Pictorial} & \multicolumn{2}{c}{Standard} \\
\cmidrule(lr){2-3}\cmidrule(lr){4-5}
& w/ dl & w/o dl & w/ dl & w/o dl \\ \midrule
\multicolumn{5}{l}{\textbf{General-purpose models}} \\ \midrule
LLaVA-HR-7B  & 34.66 & 11.08 & 35.46 & 11.98 \\
\addlinespace[2pt]
LLaVA-HR-13B & 40.20 & 10.76 & 40.73 & 11.71 \\
\addlinespace[2pt]
LLaVA-1.6-13B  & 61.24 & 30.67 & 68.32 & 44.62 \\
\addlinespace[2pt]
Qwen3.5-9B & 93.13 & 58.36 & 92.97 & \textbf{84.93} \\
\rowcolor{black!4} \hspace{1em}+ ChartAlign & \textbf{93.29} & \textbf{82.22} & 92.97 & 84.77 \\
\addlinespace[2pt]
Qwen3.5-122B-A10B & 93.45 & 64.75 & 93.45 & \textbf{87.49} \\
\rowcolor{black!4} \hspace{1em}+ ChartAlign & \textbf{93.82} & \textbf{84.29} & \textbf{93.56} & 86.90 \\
\addlinespace[2pt]
Qwen3.5-397B-A17B & 94.30 & 66.24 & \textbf{93.93} & 88.13 \\
\rowcolor{black!4} \hspace{1em}+ ChartAlign & \textbf{94.57} & \textbf{84.88} & 93.82 & \textbf{88.29} \\
\addlinespace[2pt]
DeepSeek-V4.1-Flash & 92.12 & 58.09 & \textbf{92.39} & 83.97 \\
\rowcolor{black!4} \hspace{1em}+ ChartAlign & \textbf{92.97} & \textbf{82.59} & 92.33 & \textbf{84.19} \\
\addlinespace[2pt]
InternVL3.5-8B & 89.56 & 57.77 & 90.42 & 79.61 \\
\rowcolor{black!4} \hspace{1em}+ ChartAlign & \textbf{90.36} & \textbf{75.51} & \textbf{90.47} & \textbf{79.98} \\
\midrule\multicolumn{5}{l}{\textbf{Chart-specialized models}} \\ \midrule
MatCha-PlotQA  & 30.51 & 27.48 & 41.69 & 39.19 \\
\addlinespace[2pt]
ChartLlama  & 46.91 & 18.32 & 55.48 & 29.93 \\
\addlinespace[2pt]
TinyChart  & 56.76 & 28.38 & 74.71 & \textbf{61.50} \\
\rowcolor{black!4} \hspace{1em}+ ChartAlign & \textbf{74.23} & \textbf{56.34} & \textbf{75.29} & 61.40 \\
\addlinespace[2pt]
ChartInstruct  & 48.83 & 24.12 & 65.07 & 53.25 \\
\rowcolor{black!4} \hspace{1em}+ ChartAlign & \textbf{63.47} & \textbf{46.38} & \textbf{65.18} & \textbf{53.62} \\
\addlinespace[2pt]
ChartMLLM & 68.58 & 30.62 & 78.70 & 67.73 \\
\rowcolor{black!4} \hspace{1em}+ ChartAlign & \textbf{77.48} & \textbf{64.11} & \textbf{79.18} & \textbf{68.69} \\
\bottomrule
\end{tabularx}
\endgroup
\end{table*}

\subsection{Chart2Table}
Table~\ref{tab:supp_label_c2t} separates the conditions underlying Table~\ref{tab:chart2table}.
For Qwen3.5-9B, pictorial RMS-F1 rises from 44.68 to 74.63 without numerical data labels and from 97.82 to 98.59 with them.
ChartMLLM improves in both conditions, with the larger gain again occurring without labels.
Standard-chart changes are smaller than the pictorial gains.

\begin{table*}[t]
\caption{Chart2Table RMS-F1 by numerical-label condition, on the same 535 bar and pie charts per condition as Table~\ref{tab:chart2table}. Bold marks the higher score within each model pair.}
\label{tab:supp_label_c2t}
\centering
\begingroup
\small
\setlength{\tabcolsep}{5pt}
\renewcommand{\arraystretch}{1.06}
\begin{tabularx}{\textwidth}{l*{4}{>{\centering\arraybackslash}X}}
\toprule
\multirow{2}{*}{Model} & \multicolumn{2}{c}{Pictorial} & \multicolumn{2}{c}{Standard} \\
\cmidrule(lr){2-3}\cmidrule(lr){4-5}
& w/ dl & w/o dl & w/ dl & w/o dl \\ \midrule
Qwen3.5-9B & 97.82 & 44.68 & 98.35 & \textbf{83.44} \\
\rowcolor{black!4} \hspace{1em}+ ChartAlign & \textbf{98.59} & \textbf{74.63} & \textbf{98.45} & 81.75 \\
\midrule
ChartMLLM & 82.35 & 14.51 & 92.64 & 65.04 \\
\rowcolor{black!4} \hspace{1em}+ ChartAlign & \textbf{92.55} & \textbf{62.36} & \textbf{92.99} & \textbf{65.81} \\
\bottomrule
\end{tabularx}
\endgroup
\end{table*}

\subsection{Controlled Comparisons}
Table~\ref{tab:supp_label_controls} decomposes the ChartPairs results of the ablations and training-objective comparisons in Tables~\ref{tab:ablation} and~\ref{tab:training_method_compare}.
Global pooled alignment reaches 62.41\% on unlabeled pictorial charts, compared with 82.22\% for spatial alignment with retention.
Removing retention leaves this score nearly unchanged at 82.32\%, whereas Table~\ref{tab:ablation} shows substantial degradation on ChartQA.
Retention primarily preserves external ChartQA performance in this comparison.

\begin{table*}[t]
\caption{Qwen3.5-9B ChartPairs QA accuracy (\%) by numerical-label condition for the controlled comparisons in Tables~\ref{tab:ablation} and~\ref{tab:training_method_compare}. Numerical tolerance is 10\%. Bold marks column maxima within each block, including ties.}
\label{tab:supp_label_controls}
\centering
\begingroup
\small
\setlength{\tabcolsep}{5pt}
\renewcommand{\arraystretch}{1.06}
\begin{tabularx}{\textwidth}{l*{4}{>{\centering\arraybackslash}X}}
\toprule
\multirow{2}{*}{Method (Qwen3.5-9B)} & \multicolumn{2}{c}{Pictorial} & \multicolumn{2}{c}{Standard} \\
\cmidrule(lr){2-3}\cmidrule(lr){4-5}
& w/ dl & w/o dl & w/ dl & w/o dl \\ \midrule
\multicolumn{5}{l}{\textbf{Component and correspondence ablations}} \\ \midrule
Official & 93.13 & 58.36 & 92.97 & \textbf{84.93} \\
Global pooled alignment & 93.08 & 62.41 & 93.02 & 84.61 \\
Spatial alignment w/o retention & \textbf{93.66} & \textbf{82.32} & \textbf{93.18} & 83.65 \\
Shuffled instance pairs & 65.81 & 43.50 & 93.08 & 84.50 \\
Shuffled target positions & 47.28 & 29.29 & 93.02 & 84.35 \\
\rowcolor{black!4} \modelname{} (full) & 93.29 & 82.22 & 92.97 & 84.77 \\
\midrule\multicolumn{5}{l}{\textbf{Training objectives}} \\ \midrule
Visual QA-SFT & \textbf{94.78} & \textbf{83.71} & \textbf{94.78} & \textbf{88.50} \\
Global-feature MMD & 93.50 & 77.90 & 92.92 & 84.50 \\
\rowcolor{black!4} \modelname{} & 93.29 & 82.22 & 92.97 & 84.77 \\
\bottomrule
\end{tabularx}
\endgroup
\end{table*}

\subsection{Chart Types}
Table~\ref{tab:supp_chart_types} breaks down Qwen3.5-9B performance by the four primary chart types.
Rendering subtypes are pooled by their numbers of correct answers and questions.
Without numerical data labels, pictorial bar charts gain 32.72 percentage points, compared with 5.19 for pie charts and 4.00 for scatter plots, while line-chart accuracy remains at 94.00\%.
The aggregate gain is therefore driven mainly by bar charts, which also make up most test questions.
The changes are not uniformly positive: labeled pictorial scatter accuracy decreases by 3.33 points, and unlabeled standard pie accuracy decreases by 2.22 points.

\begin{table*}[t]
\caption{Qwen3.5-9B accuracy (\%) by chart type on \dataname{}, using 10\% numerical tolerance. ``dl'' denotes numerical data labels, and $n$ is the number of questions per condition. Bold marks the higher score within each pair (ties unbolded).}
\label{tab:supp_chart_types}
\centering
\begingroup
\small
\setlength{\tabcolsep}{5pt}
\renewcommand{\arraystretch}{1.15}
\begin{tabularx}{\textwidth}{lrl*{4}{>{\centering\arraybackslash}X}}
\toprule
\multirow{2}{*}{Chart type} & \multirow{2}{*}{$n$} & \multirow{2}{*}{Method}
& \multicolumn{2}{c}{Pictorial Chart} & \multicolumn{2}{c}{Standard Chart} \\
\cmidrule(lr){4-5}\cmidrule(lr){6-7}
& & & w/ dl & w/o dl & w/ dl & w/o dl \\
\midrule
Bar & 1,308 & Official & 93.35 & 58.10 & \textbf{93.35} & 92.13 \\
\rowcolor{black!4} & & \modelname{} & \textbf{93.58} & \textbf{90.83} & 93.27 & \textbf{92.28} \\
\midrule
Pie & 270 & Official & 94.81 & 37.04 & 97.04 & \textbf{51.48} \\
\rowcolor{black!4} & & \modelname{} & \textbf{96.67} & \textbf{42.22} & 97.04 & 49.26 \\
\midrule
Line & 150 & Official & 93.33 & 94.00 & 93.33 & \textbf{97.33} \\
\rowcolor{black!4} & & \modelname{} & 93.33 & 94.00 & \textbf{94.00} & 96.00 \\
\midrule
Scatter & 150 & Official & \textbf{88.00} & 63.33 & 82.00 & 70.00 \\
\rowcolor{black!4} & & \modelname{} & 84.67 & \textbf{67.33} & 82.00 & \textbf{72.00} \\
\bottomrule
\end{tabularx}
\endgroup
\end{table*}

\FloatBarrier

\end{document}